\documentclass[letterpaper, 10 pt, conference]{ieeeconf}  

\IEEEoverridecommandlockouts                              

\usepackage{kotex}
\usepackage{booktabs}
\usepackage{amsmath}
\usepackage{amssymb}
\usepackage{graphicx}
\usepackage{arydshln}

\title{\LARGE \bf
Camera-Agnostic Robot Navigation via Cross-Embodiment Transfer
}

\author{
Chanuk Yang$^{1}$
Joochan Kim$^{2}$
Tackgeun You$^{1}$
Hwasup Lim$^{1}$%
    \thanks{$^{1}$Korea Institute of Science and Technology (KIST)}%
    \thanks{$^{2}$Purdue University}%
}

\begin{document}

\maketitle
\thispagestyle{empty}
\pagestyle{empty}



\begin{abstract}
We propose a camera-agnostic robot navigation planner that leverages cross-embodiment transfer from vehicle navigation data.
The dependence on camera rig and embodiment-specific navigation rules blocks data scaling by combining multiple navigation data collections into a single large-scale training dataset.
We unify multi-view camera rigs into a single foundational camera model and devise embodiment-aware planner to tackle bottleneck on the data scaling. 
To unify camera rig, we augment off-the-shelf 3D foundation model with camera-ray embeddings within the navigation planner and train the resulting model using both pinhole and fisheye camera data.
Furthermore, to training and evaluate cross-embodiment transfer on the robot domain, we adapt Predictive Driver Model (PDM) score for autonomous vehicle driving into robot navigation.
We quantitatively demonstrate positive car-to-robot embodiment transfer by showing that training with heterogeneous embodiment data improves zero-shot navigation performance on the target robot.
The proposed model is trained on publicly available heterogeneous embodied navigation datasets and evaluated on held-out public robot navigation datasets as well as in closed-loop simulations with unseen scenarios.
We further validate the proposed navigation planner through long-range real-world experiments.
\end{abstract}


\section{Introduction}

Visual navigation is a core capability for mobile robots to perceive their surroundings and to make navigation decisions in complex environments.
Learning-based navigation utilizes large-scale visual navigation data to learn navigation behavior in various environments.
However, unlike generic image data, navigation data encompasses not only visual observations but also embodiment-dependent states, sensor configurations, and trajectories, actions, resulting in high costs for collection and re-use~\cite{shah2023gnm,hirose2023exaug,doshi2025crossformer}.
Large-scale autonomous-driving datasets are typically collected using fixed and calibrated multi-camera sensor rigs on a given vehicle platform~\cite{caesar2020nuscenes,sun2020waymo}.
In contrast, robotic platforms exhibit considerable variations in embodiment, camera type, and viewing direction due to differences in operational requirements~\cite{shah2023gnm,hirose2023exaug,wang2026xnav,zhang2026navfom}.
In robotic navigation, wide-FOV camera configurations are often used to provide broader near-field coverage, and camera mounting may vary across robotic embodiments~\cite{tahara2022exdof}.

Variation in camera configuration alters the visual observation distribution for the same scene~\cite{yogamani2019woodscape,tirado2025anycalib}.
Embodiment variation changes the trajectory, action distribution and feasible motion even for the same navigation objective~\cite{shah2023gnm,hirose2023exaug,doshi2025crossformer}.
As a result, it is difficult to directly reuse image–state–trajectory data collected from one platform on another. Consequently, the data acquisition burden increases because navigation data must be re-collected or adapted for every new embodiment, camera configuration~\cite{hirose2023exaug,tahara2022exdof}.

Prior work has explored shared action representations \cite{shah2023gnm,shah2023vint}, geometric augmentation \cite{hirose2023exaug}, embodiment conditioning \cite{doshi2025crossformer,wang2026xnav}, and unified navigation models \cite{zhang2026navfom} to utilize heterogeneous robot data.
However, these approaches primarily focus on cross-robot generalization or unified multi-embodiment policies.
The extent to which vehicle navigation data provides positive transfer to a target robot under heterogeneous camera configurations has not been systematically quantified.

In this paper, we propose a camera-agnostic robot navigation planner that combines a common camera-ray representation with cross-embodiment joint training.
The key insight of this paper is that while navigation data from different embodiments differ significantly in camera projection and motion scale, they share visual navigation cues such as traversable space, scene geometry, and interactions with surrounding agents.
Therefore, we represent heterogeneous camera projections using a common camera-ray representation and explicitly account for embodiment-dependent motion and
scoring differences.
Together, these components are designed to facilitate cross-embodiment transfer from vehicle navigation data to robot navigation.
Our framework builds upon the propose-and-score navigation architecture of DrivoR~\cite{kirby2026drivor}, while introducing a ray-embedded visual backbone and cross-embodiment trajectory, scoring formulations for robot navigation.

\begin{figure*}[t]
    \centering
    \includegraphics[width=0.90\textwidth]{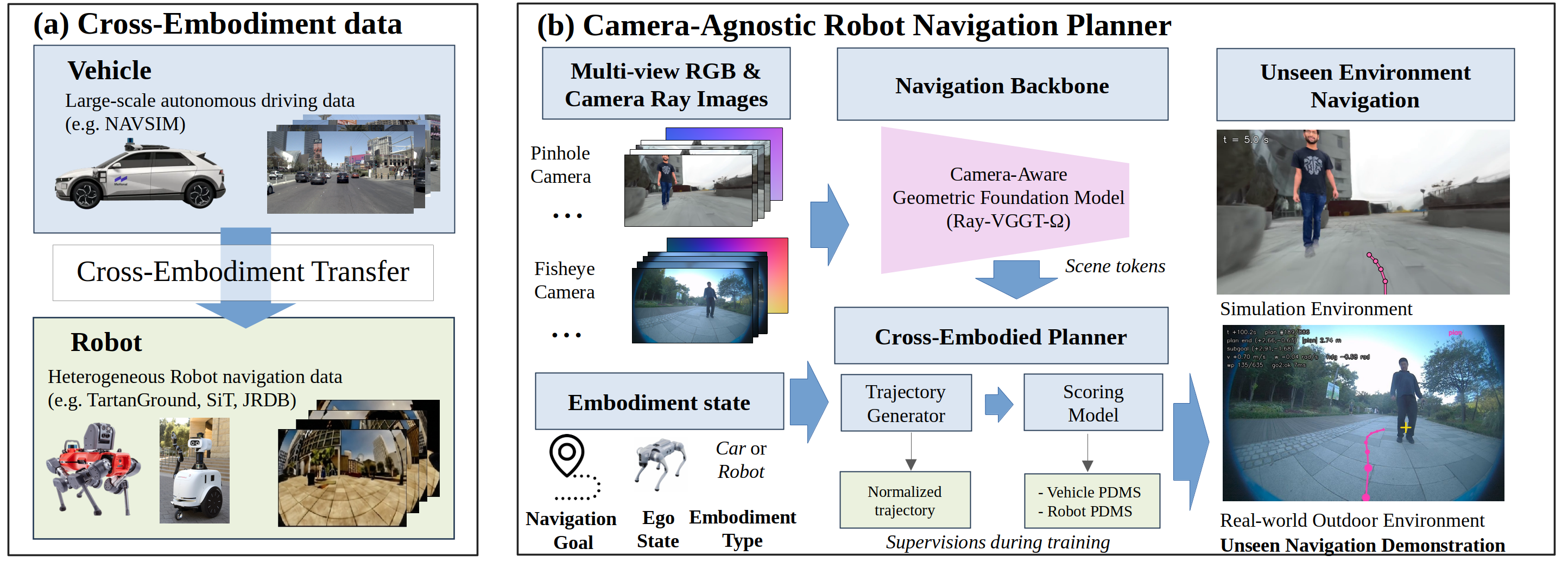}
    \vspace{-3mm}
    \caption{Overall framework of Camera-Agnostic Robot Navigation. We leverage heterogeneous vehicle and robot navigation data for cross-embodiment transfer while unifying different camera rigs through a camera-aware 3D foundation model. The embodiment-aware planner generates and scores trajectories across domains, enabling zero-shot robot navigation in unseen environments.}
    \label{fig:overview}
    \vspace{-3mm}
\end{figure*}

Our evaluation proceeds from representation-level analysis to open-loop planning, closed-loop navigation, and real-world deployment. First, it evaluates the camera generalization of Ray-embedded VGGT-$\Omega$ by measuring geometry reconstruction performance in held-out camera configurations. Next, it analyzes positive transfer resulting from the addition of vehicle data by performing open-loop evaluations on a public mobile-robot dataset held out from training and adapted for navigation evaluation. We further evaluate navigation success and collision avoidance under fisheye and pinhole camera configurations in closed-loop unseen pedestrian scenarios, together with real-world deployment feasibility.
The overall pipeline of proposing method is shown in Fig~\ref{fig:overview}.

The main contributions of this paper are as follows:
\begin{itemize}
    \item \textbf{Camera-Agnostic Ray-embedded VGGT-Ω}, which constructs pixel-wise viewing rays from pinhole and fisheye cameras as pixel-wise camera-ray maps and encodes these maps into camera-ray embeddings in geometry-pretrained VGGT-$\Omega$.

    \item \textbf{A Cross-Embodiment Joint Training framework} that combines an Embodiment-Canonical trajectory representation and robot-adapted PDM supervision to train a single propose-and-score planner on vehicle and robot navigation data.

    \item \textbf{Quantitative validation of positive car-to-robot embodiment transfer} in which vehicle navigation data improves the performance of the target robot through open-loop evaluations of a held-out public robot dataset and closed-loop evaluations of unseen scenarios. Additionally, the deployment feasibility of the proposed planner is verified through long-range real-world experiments.
\end{itemize}

\section{Related Work}

\paragraph{Learning-based \& Cross-Embodiment Navigation}

Learning-based visual navigation has evolved toward learning generalizable navigation policies by leveraging navigation experiences collected across diverse robots and environments.
GNM~\cite{shah2023gnm} demonstrated the potential of utilizing heterogeneous robot data by training on navigation data from different platforms using a common goal-conditioned formulation, 
while ViNT~\cite{shah2023vint} extended this approach into a large-scale visual navigation foundation model, showcasing positive transfer across various robot platforms.
CityWalker~\cite{liu2025citywalker} further expanded the scale and diversity of navigation data by extracting action supervision from large-scale web-based walking and driving videos, enabling generalizable navigation in dynamic urban environments.
Additionally, LoGoPlanner~\cite{peng2026logoplanner} mitigated localization dependency by integrating metric-aware visual geometry into the navigation policy, while MM-Nav~\cite{xu2026mmnav} performed visual navigation—including dynamic obstacle avoidance—by leveraging multi-view visual observations.

Cross-embodiment learning, which aims to share data collected across different embodiments, is also an active area of research.
ExAug~\cite{hirose2023exaug} enabled the reuse of heterogeneous navigation experiences by compensating for differences in robot configurations and camera geometries through geometric augmentation.
CrossFormer~\cite{doshi2025crossformer} trained multiple embodiments with varying sensors, actuators, and control frequencies using a single shared policy. 
X-Nav~\cite{wang2026xnav} proposed a cross-embodiment navigation approach employing the same end-to-end navigation policy across wheeled and quadruped robots.
More recently, NavFoM~\cite{zhang2026navfom} processed large-scale navigation data (including wheeled robots, quadrupeds, drones, and vehicles) and diverse camera configurations within a unified navigation model, and X-NavDP~\cite{yang2026xnavdp} leveraged heterogeneous embodiment data to enhance the generalization of diffusion-based navigation policies.
These studies primarily aim to apply a single policy to various embodiments or to generalize to unseen embodiments. In contrast, this study focuses on quantitatively analyzing the positive transfer provided by the inclusion of large-scale vehicle navigation data to the navigation performance of a target robot, while accounting for heterogeneous camera configurations.

\paragraph{Visual Geometry Foundation Models}

Recent visual geometry foundation models have evolved toward jointly estimating various geometric quantities—such as camera parameters, depth, point maps, and point tracks—from multi-view images within a single feed-forward architecture. VGGT~\cite{wang2025vggt} demonstrated that such visual geometry can be estimated simultaneously using a unified Transformer and that the resulting pretrained geometry representations can serve as backbones for downstream vision tasks; subsequently, VGGT-$\Omega$~\cite{wang2026vggtomega} extended this approach to both static and dynamic scenes through large-scale training and scalable scene representation.

Meanwhile, research into visual geometry is also underway to directly handle various camera projections.
UniK3D~\cite{piccinelli2025unik3d} performed monocular metric 3D estimation across diverse camera models—including fisheye and panoramic cameras—by utilizing a spherical 3D representation that does not rely on the pinhole assumption and a model-independent ray representation.
Depth Anything 3 (DA3)~\cite{lin2026da3} estimates spatially consistent geometry across an arbitrary number of views and unifies depth and camera geometry into a single prediction target via a unified depth-ray representation.
While these studies demonstrate the effectiveness of ray-based representations in unifying different camera projections, they primarily focus on 3D reconstruction or depth estimation itself.
In this study, we integrate such camera-ray representations into a navigation-oriented VGGT-$\Omega$ backbone, enabling the processing of pinhole and fisheye camera observations within a common representation and linking this to cross-embodiment robot navigation.
\section{Methods}


\begin{figure}[t]
    \centering    \includegraphics[width=0.48\textwidth]{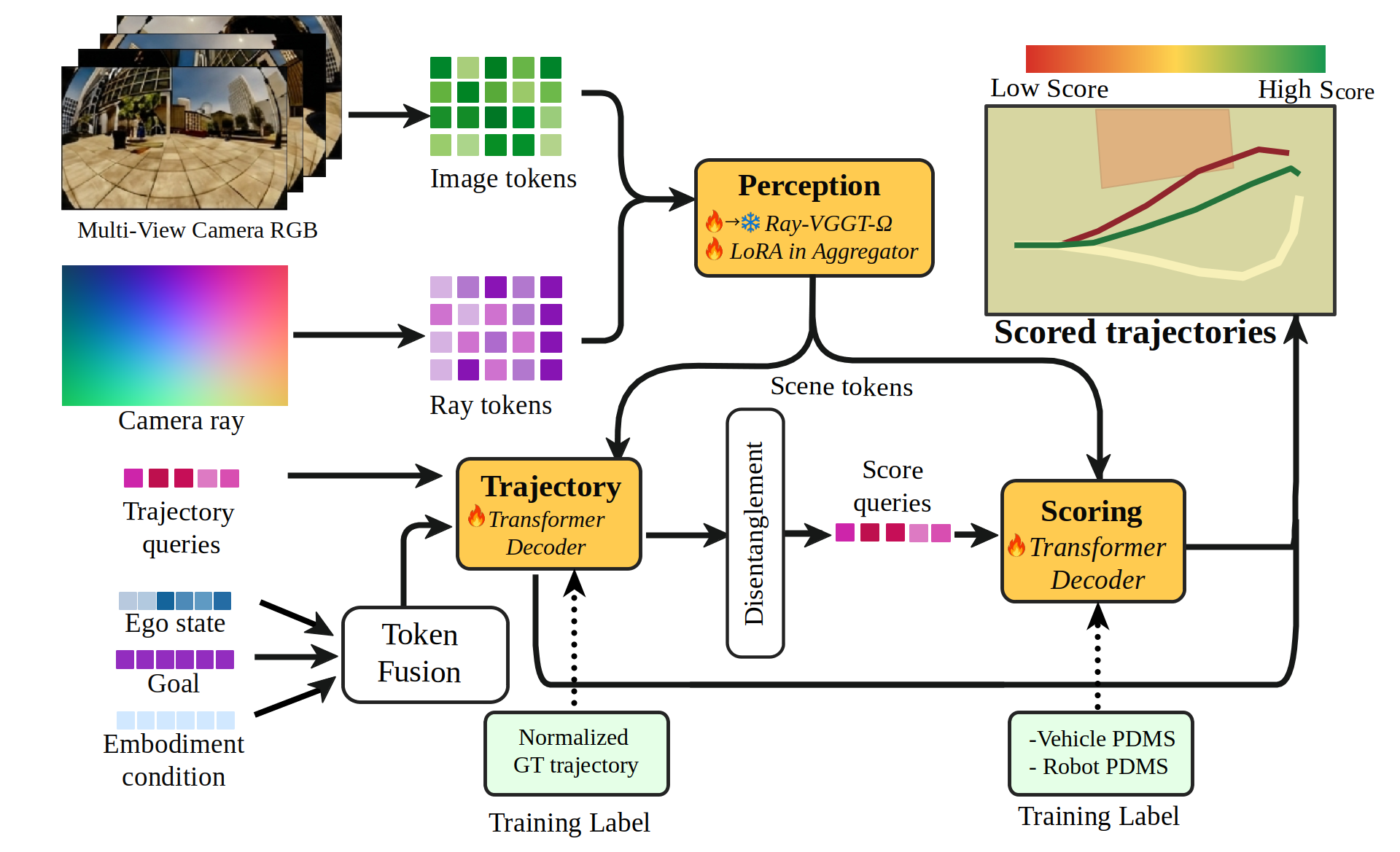}
    \vspace{-3mm}
    \caption{Architecture of the Camera-Agnostic Robot Navigation. Ray-VGGT-\(\Omega\) is fully fine-tuned in Stage 1 and subsequently frozen in Stage 2, where only the LoRA adapters and navigation planner are trained.}
    \label{fig:architecture}
    \vspace{-3mm}
\end{figure}

Our planner architecture is shown in Fig~\ref{fig:architecture}.
All camera views are input into the VGGT-$\Omega$ aggregator as a single frame sequence. 
In the final aggregator output, 16 VGGT register tokens per RGB view are selected, excluding the camera token for each RGB view. We refer to these selected register tokens as scene tokens, which are shared by the trajectory and scoring decoders.
The trajectory decoder and scoring decoder have the same structure as DrivoR~\cite{kirby2026drivor}.
The planner takes the multi-view RGB images $\mathcal I=\{I_v\}_{v=1}^{V}$ and the ego state $\mathbf s$ as input, and generates $N$ future trajectory proposals $\{\boldsymbol\tau_n\}_{n=1}^{N}$. Each proposal consists of SE(2) poses  with size of $T$ expressed in the current ego frame, $\boldsymbol\tau_n=\{(x_{n,t},y_{n,t},\psi_{n,t})\}_{t=1}^{T}$.

\subsection{Ray-embedded VGGT-$\Omega$}

\paragraph{Camera-ray representation}
Standard RGB patch tokens do not explicitly represent lens projection. To compensate for this, a dense ray field is constructed by calculating the unit ray $\mathbf r(u,v)\in\mathbb R^3$, which is pointed to by pixel $(u,v)$ in camera coordinates. For the Fisheye dataset, the Double Sphere parameters $(f_x,f_y,c_x,c_y,\xi,\alpha)$ stored in the dataset registry are used, while for the Pinhole dataset, the camera intrinsic matrix $K$, adjusted for resized images, is used.

\paragraph{Ray tokenization}
The dense ray field passes through camera-ray embedding module, which is separated from the RGB image. First, it is downsampled to the image patch grid using antialiased bilinear interpolation, and each vector is normalized to unit length. 
Each Cartesian component is lifted by a sinusoidal Fourier encoding, then projected to the token dimension by a feature/token projection.

Ray tokens are grouped into a single additional ray frame and appended after all RGB views. Since the Aggregator assigns a learned camera/register-token slot different from the RGB frames to this ray frame, the network can distinguish between ray tokens and image tokens. The ray frame transmits lens information to the RGB views through frame attention and inter-frame attention, while the ray-frame tokens are discarded from the final Aggregator output.

\paragraph{Parameter-efficient adaptation}
Ray-embedded VGGT-$\Omega$ is first trained with geometric supervision in Stage 1, including the camera-ray embedding branch.
The resulting geometry-adapted checkpoint is used to initialize the navigation backbone in Stage 2.
During navigation training, the backbone parameters are frozen, while LoRA adapters are inserted into the query and value projections of all frame-attention and inter-frame-attention blocks.
The feature projection neck and the subsequent trajectory and scoring decoders are trained from scratch.

\subsection{Cross-embodiment Joint Training}

Vehicle and robot data are jointly trained by sharing a single backbone, trajectory decoder, and scoring decoder. The two embodiment differ not only in camera geometry but also in motion scales and score definitions over 4 seconds. We specify the platform class using embodiment conditioning and scale the regression using dataset-wise trajectory normalization. On the other hand, when calculating the metric target, we restore the trajectory to meter units and apply the PDM scorer appropriate for each embodiment.

\paragraph{Embodiment conditioning}
A binary embodiment indicator $e\in\{0,1\}$ is assigned to each sample, where $e=0$ represents vehicle data and $e=1$ represents robot data.
The indicator is concatenated with the ego state before linear projection to form an embodiment-conditioned ego embedding, which is subsequently fused with the goal embedding in the Token Fusion module. 

\paragraph{Goal conditioning}
The Goal Point is the 2D point $\mathbf g=(g_x,g_y)$ represented in the current ego frame.
During training, the 5-second waypoint of the expert trajectory is used as a proxy for the Goal Point. 
It also normalized to the same dataset scale as the trajectory, $\lambda_c$. The model input for dataset $c$ is $\bar{\mathbf g}=\mathbf g/\lambda_c$. $\bar{\mathbf g}$ is embedded in a separate Linear layer, concatenated with the ego embedding, and then passed through a fusion layer to form a single conditioned ego token. This token is added to all learnable proposal queries.

During training, lateral jitter is applied to the Goal Point. Let $\mathbf t$ be the unit tangent from the 4-second waypoint to the 5-second waypoint, and let $\mathbf n=(-t_y,t_x)$ be its perpendicular direction, then
\begin{equation}
    \widetilde{\mathbf g}
    = \bar{\mathbf g} + \epsilon\mathbf n,
    \qquad \epsilon\sim\mathcal N(0,\sigma_g^2)
\end{equation}

\paragraph{Dataset-wise trajectory normalization}
When regressing the vehicle and robot trajectories together in meters, the difference in motion scale between the datasets can dominate the regression loss. To reduce this, we set the motion scale of dataset $c$ to $\lambda_c$ and normalize only the position as follows.
\begin{equation}
    \bar{\boldsymbol\tau}_{t}
    = \left(\frac{x_t}{\lambda_c},
             \frac{y_t}{\lambda_c},
             \psi_t\right),
    \qquad t=1,\ldots,T
    \label{eq:dataset_traj_norm}
\end{equation}
Heading is independent of the length scale, so it is not normalized. 

Regression supervision is also considered in the normalized space. If the best-of-$N$ L1 loss is applied to the $N$ proposals of the decoder layer $l$,
\begin{equation}
    \mathcal L_{\mathrm{traj}}
    = \sum_{l=0}^{L}.
      \min_{n\in\{1,\ldots,N\}}
      \frac{1}{T}\sum_{t=1}^{T}
      \left\|
      \widehat{\bar{\boldsymbol\tau}}^{(l,n)}_t
      -\bar{\boldsymbol\tau}^{\mathrm{gt}}_t
      \right\|_1 
    \label{eq:normalized_traj_loss}
\end{equation}
where the hat means the inference of the values.

\subsection{Robot-adapted PDM Score}

The original PDM Score~\cite{dauner2024navsim} is designed for road vehicles
based on vehicle footprints, lane topology, and driving dynamics.
We retain the original NAVSIM definition for vehicle samples, while adapting
the geometry, Drivable-area Compliance (DAC), Ego Progress (EP), Comfort,
and obstacle-related metrics for robot navigation.

Robot trajectory proposals are resampled and rolled out using a
point-tracking controller and an omnidirectional robot model.
Dynamic No-at-fault Collision (NOC) and Time-to-Collision (TTC) follow
the original PDM event logic with a robot-sized footprint.
Static NOC and TTC are computed from the clearance to non-traversable
regions, and the final NOC and TTC are given by the minimum of their
dynamic and static counterparts.

Robot Comfort is evaluated from yaw rate rather than vehicle-specific
longitudinal and lateral dynamic constraints. A trajectory is considered
comfortable when its absolute yaw rate remains below max yaw rate threshold
throughout the rollout. For robot navigation, DAC is defined by the semantic surface traversed by the trajectory rather than lane-based binary compliance, assigning scores of 1.0, 0.5, and 0 to sidewalk, road, and other regions, respectively, and averaging them over the trajectory.


Since robot datasets do not provide lane centerlines, we use the expert
future trajectory as the reference polyline $\mathcal C$.
The progress score is defined as
\begin{equation}
\mathrm{EP}(\boldsymbol{\tau})
=
\operatorname{clip}\!\left(
\frac{
s_{\mathcal C}(\mathbf p_T)-s_{\mathcal C}(\mathbf p_1)
}{
L_{\mathcal C}
},0,1\right)
\exp\!\left(
-\frac{d(\mathbf p_T,\mathcal C)}{\sigma_{\mathrm{lat}}}
\right)
\label{eq:robot_ep}
\end{equation}
where $s_{\mathcal C}(\mathbf p)$ denotes the arc-length coordinate of the projection of $\mathbf p$ onto the reference polyline $\mathcal C$, and $L_{\mathcal C}$ is the total arc length of $\mathcal C$. 
The function $d(\mathbf p_T,\mathcal C)$ denotes the minimum Euclidean distance between the terminal position and the reference polyline, while $\sigma_{\mathrm{lat}}$ controls the sensitivity to lateral deviation.
Following DrivoR~\cite{kirby2026drivor}, the predicted PDM components are aggregated using the same scoring formulation, and the trajectory proposal with the highest aggregated score is selected as the final trajectory.


\section{Experiments}


\subsection{Implementation details}

\subsubsection{Dataset settings}

We jointly train on TartanGround, NAVSIM, and SiT~\cite{bae2023sit}, using 41,967 robot samples and
41,967 vehicle samples (exactly 1:1). We evaluate on JRDB~\cite{martin2021jrdb} without fine-tuning,
using 843 Moving and 74 Avoidance samples. Embodiment and camera type of the datasets are classified in Table~\ref{tab:dataset_settings}

\begin{table}[t]
\centering
\small
\setlength{\tabcolsep}{4pt}
\caption{Embodiments and camera models used in this study.}
\label{tab:dataset_settings}
\begin{tabular}{@{}lllc@{}}
\toprule
\textbf{Dataset} & \textbf{Embodiment Type} & \textbf{Cam. Type} & \textbf{Normalize$(\lambda_c)$}\\
\midrule
TartanGround & Legged / wheeled & Fisheye & 6.3 \\ 
NAVSIM       & Vehicle          & Pinhole 
& 20.2 \\ 
SiT          & Mobile robot     & Pinhole & 2.7 \\ 
JRDB (eval.) & Mobile robot     & Pinhole & 2.9 \\ 
\bottomrule
\end{tabular}
\vspace{-5mm}
\end{table}

\subsubsection{Training Strategy}

\paragraph{Stage 1: Geometric pretraining}
We fine-tune VGGT-$\Omega$ with camera-ray embeddings on 45 TartanGround environments, holding out three for evaluation. Each sample comprises four $512\times320$ views rendered on-the-fly using one of 30 uniformly sampled virtual rigs (8 pinhole and 22 fisheye), with a shared ray field as an additional input frame. Training combines scale-aligned camera/world-frame point and depth losses, relative-pose supervision, and auxiliary gradient, confidence, and FoV terms. Ray inputs and depth back-projection share the Double Sphere model. We use AdamW with an initial learning rate of $5\times10^{-6}$, weight decay $0.05$, and cosine annealing for 10 epochs of 800 iterations, with six samples per GPU.

\paragraph{Stage 2: Navigation training}
We freeze the geometry-pretrained backbone and train rank-32 LoRA adapters on the query/value projections of frame and inter-frame attention, together with the feature projection, decoders, and prediction heads. Both decoders use four transformer blocks with hidden/FFN dimensions of 256/1,024. Trajectory and metric-prediction losses have unit weights. Trajectories and subgoals are normalized by dataset-specific scales, with Gaussian lateral subgoal jitter ($\sigma=0.146$); metric targets remain in meters. Training uses AdamW with weight decay $0.01$ for 20 epochs on 3 NVIDIA H200 GPUs, with a per-GPU batch size of 16.

\paragraph{Compared Model Configurations}

All learned configurations share the same propose-and-score planner architecture adapted from DrivoR~\cite{kirby2026drivor}, including its trajectory proposal and scoring decoder design. 
We vary the visual backbone and training data while keeping these downstream components fixed. 
Go2-DrivoR\cite{kim2026taming} and Ray-embedded VGGT-$\Omega$ based planner are evaluated under robot-only and Robot+NAVSIM joint-training settings. 
The input resolutions are $378\times238$ for Go2-DrivoR and $384\times240$ for Ray-embedded VGGT-$\Omega$, following their respective patch sizes.

\subsubsection{Closed-loop Experimental Setup}

\paragraph{ReaDy-Go Simulation}
We evaluate each model and camera configuration over 80 episodes in ReaDy-Go~\cite{yoo2026readygo}, comprising four routes with 20 pedestrian-interaction scenarios each. RGB observations are rendered from a static 3D Gaussian splatting scene with pre-generated pedestrian motions. Both camera configurations provide four views: a TartanGround fisheye square rig and a SiT-calibrated pinhole rig with the rear camera oriented at $180^\circ$. Simulation and control run at 20\,Hz, while planning runs at 2\,Hz, all in simulation time. Subgoals are reference-route waypoints approximately 2\,m ahead, and both subgoals and predicted trajectories use a 2\,m normalization scale. The highest-scoring proposal is executed by a point-tracking controller with a 3\,m reference point.





\begin{figure}[t]
    \centering
    \includegraphics[width=\columnwidth]{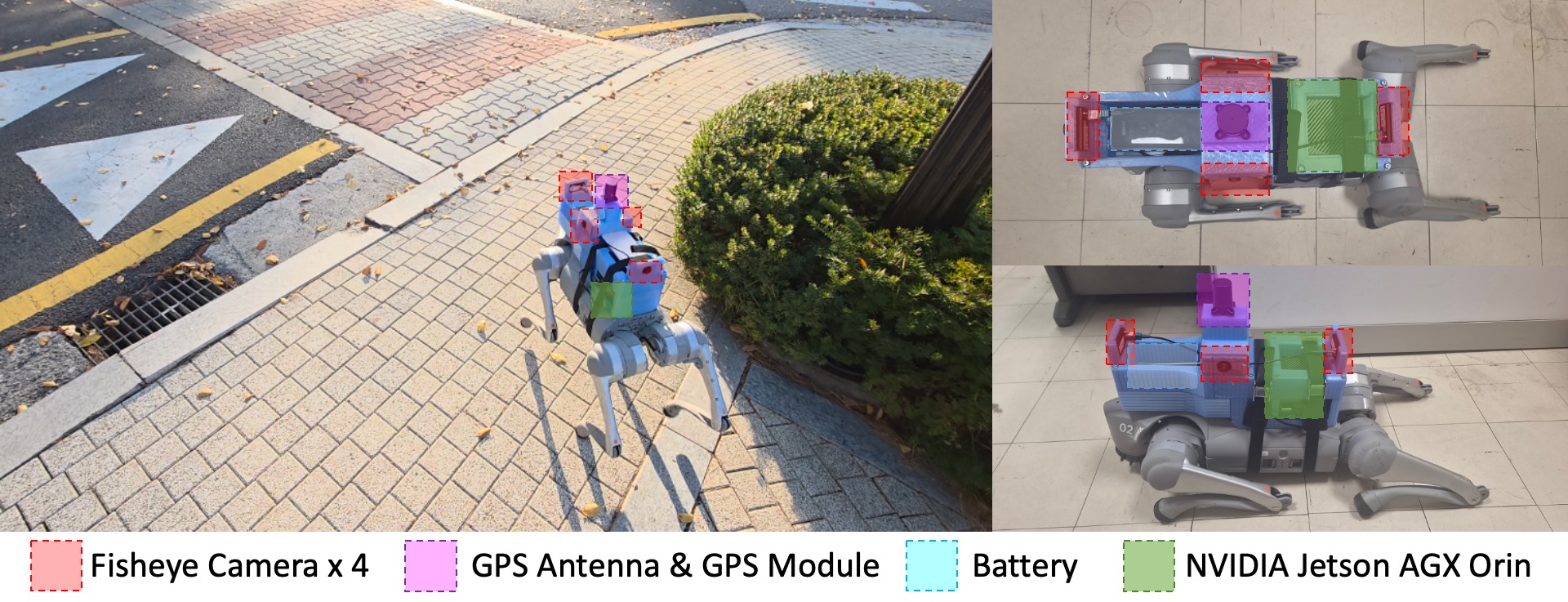}
    \vspace{-5mm}
    \caption{Multi-view fisheye cameras and NVIDIA Jetson AGX Orin embedded system mounted on the top of Unitree Go2 quadruped robot.}
    \label{fig:go2frame}
    \vspace{-5mm}
\end{figure}

\paragraph{Real-world Deployment}
We further evaluate the proposed planner in a real-world outdoor environment using a Unitree Go2.
The overall system are shown in Fig~\ref{fig:go2frame}.
Four Leopard Imaging Owl fisheye cameras with a $202^\circ$ FoV are mounted in the front, left, right, and rear directions to provide surround-view RGB observations.
The cameras are connected through a GMSL interface and hardware-synchronized to provide temporally aligned multi-view observations.
A U-blox GNSS receiver is used for global positioning, and the navigation route is defined by GPS waypoints, from which a local subgoal is selected along the route and provided to the planner.
The planner is deployed on an NVIDIA Jetson AGX Orin.
The same point-tracking controller and motion constraints used in the closed-loop simulation are applied.

\subsection{Camera-Agnostic Backbone Evaluation}

\begin{table*}[t]
\centering
\caption{
Quantitative evaluation of VGGT-$\Omega$ under unseen camera configurations on TartanGround dataset.
}
\label{tab:camera_generalization}
\begin{tabular}{llccccc}
\toprule
\textbf{Model} &
\textbf{Input Image Projection} &
\textbf{ACC $\downarrow$} &
\textbf{Comp. $\downarrow$} &
\textbf{NC $\uparrow$} &
\textbf{F1@0.5 $\uparrow$} &
\textbf{RAcc@5 $\uparrow$} \\
\midrule

VGGT-$\Omega$ (baseline)
& Pinhole
& 0.886 & 0.802 & 0.789 & 0.626 & 63.6 \\

& Double sphere
& 1.312 & 2.270 & 0.704 & 0.545 & 7.6 \\
\cdashline{2-7}
& Mixed
& 1.279 & 2.157 & 0.710 & 0.551 & 11.9 \\

\midrule

VGGT-$\Omega$ (fine-tuned)
& Pinhole
& \textbf{0.462} & \textbf{0.414} & \textbf{0.820} & \textbf{0.757} & \textbf{98.5} \\

& Double sphere
& 0.470 & 0.351 & \textbf{0.847} & 0.790 & 77.7 \\
\cdashline{2-7}
& Mixed
& 0.469 & 0.356 & \textbf{0.845} & 0.788 & 79.3 \\

\midrule

Ray-embedded VGGT-$\Omega$ (fine-tuned)
& Pinhole
& 0.479 & 0.422 & 0.818 & 0.751 & \textbf{98.5} \\

& Double sphere
& \textbf{0.448} & \textbf{0.342} & 0.846 & \textbf{0.801} & \textbf{86.5} \\
\cdashline{2-7}
& Mixed
& \textbf{0.450} & \textbf{0.348} & 0.844 & \textbf{0.797} & \textbf{87.4} \\

\bottomrule
\end{tabular}

\end{table*}

\begin{figure}[t]
    \centering
    \includegraphics[width=\columnwidth]{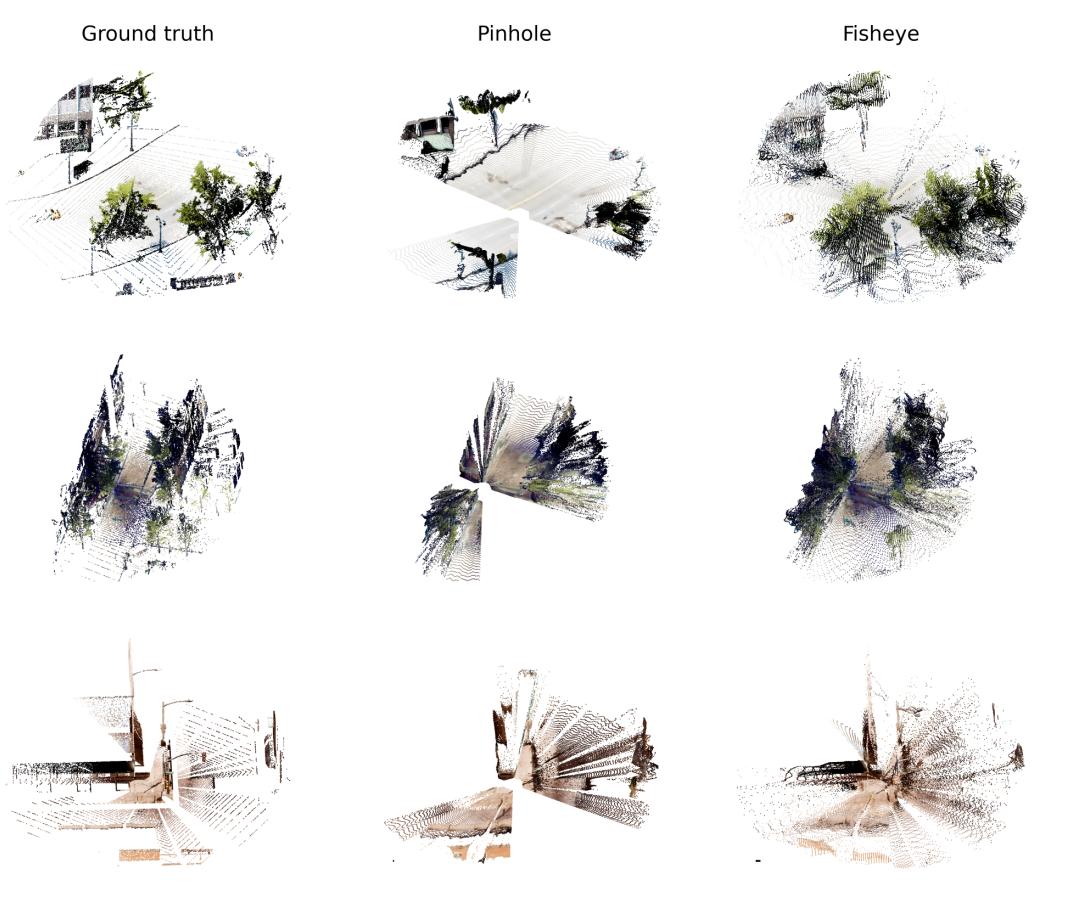}
    \vspace{-10mm}
    \caption{Qualitative results of Ray-embedded VGGT-$\Omega$ on unseen TartanGround environments.}
    \label{fig:vggto-results}
    \vspace{-5mm}
\end{figure}

Table~\ref{tab:camera_generalization} evaluates geometric generalization across camera projections. ACC and Comp. measure reconstruction accuracy and coverage, respectively, while NC evaluates surface-normal consistency and F1@0.5 summarizes reconstruction precision and recall at the specified distance threshold. RAcc@5 denotes the fraction of relative camera rotations with angular error below $5^\circ$. Pre-trained VGGT-$\Omega$ exhibited substantial degradation under the Double Sphere projection, with RAcc@5 decreasing from 63.6 to 7.6. Fine-tuning largely recovered the performance, while camera-ray conditioning further improved Double Sphere RAcc@5 from 77.7 to 86.5, with comparable Pinhole performance. These results indicate that explicit camera-ray conditioning improves robustness to camera projection changes. 

Figure~\ref{fig:vggto-results} provides qualitative comparisons on three unseen TartanGround environments. Each row compares the full-cubemap ground-truth point cloud with reconstructions produced by the Ray-embedded VGGT-$\Omega$ from four pinhole or double-sphere fisheye views at the same sequence timestamp. The reconstructions preserve recognizable road and building structures under both camera configurations, while the fisheye inputs provide broader spatial coverage owing to their wider field of view and different camera orientations. These examples illustrate the ability of a single ray-conditioned backbone to reconstruct scenes from different calibrated camera configurations.



\subsection{Open-loop Cross-Embodiment Transfer Evaluation}

\begin{table*}[!t]
\centering
\caption{Open-loop navigation performance on JRDB.}
\label{tab:openloop}

\footnotesize
\setlength{\tabcolsep}{5pt}
\renewcommand{\arraystretch}{0.93}
\setlength{\aboverulesep}{0.2ex}
\setlength{\belowrulesep}{0.2ex}

\begin{tabular}{lllccccc}
\toprule
\textbf{Method} &
\textbf{Training Data} &
\textbf{Split} &
\textbf{NOC $\uparrow$} &
\textbf{EP $\uparrow$} &
\textbf{TTC $\uparrow$} &
\textbf{Comfort $\uparrow$} &
\textbf{Total $\uparrow$} \\
\midrule

\multicolumn{8}{l}{\textit{Reference and Non-learned Baselines}} \\

GT Trajectory
& --
& Moving
& 0.980 & 0.811 & 0.992 & 0.992 & 0.898 \\
& & Avoidance
& 0.959 & 0.830 & 0.946 & 0.932 & 0.859 \\
\cdashline{1-8}

Constant Velocity
& --
& Moving
& 0.949 & 0.696 & 0.966 & 1.000 & 0.823 \\
& & Avoidance
& 0.649 & 0.468 & 0.689 & 1.000 & 0.429 \\
\cdashline{1-8}

Stop
& --
& Moving
& 0.991 & 0.000 & 1.000 & 1.000 & 0.578 \\
& & Avoidance
& 0.973 & 0.000 & 1.000 & 1.000 & 0.568 \\

\midrule

\multicolumn{8}{l}{\textit{Existing Planners}} \\

DrivoR (original) \cite{kirby2026drivor}
& Car only
& Moving
& \textbf{0.974} & 0.524 & 0.983 & \textbf{1.000} & 0.774 \\
& & Avoidance
& 0.946 & 0.387 & 0.973 & \textbf{1.000} & 0.692 \\
\cdashline{1-8}

CityWalker \cite{liu2025citywalker}
& Pretrained
& Moving
& 0.973 & 0.610 & \textbf{0.995} & 0.953 & 0.806 \\
& & Avoidance
& 0.932 & 0.510 & 0.946 & 0.811 & 0.696 \\
\cdashline{1-8}

X-NavDP \cite{yang2026xnavdp}
& Pretrained
& Moving
& 0.973 & 0.419 & 0.989 & 0.956 & 0.725 \\
& & Avoidance
& 0.892 & 0.485 & 0.959 & 0.932 & 0.667 \\

\midrule

\multicolumn{8}{l}{\textit{Learned Planner Configurations}} \\
Go2-DrivoR \cite{kim2026taming}
& Robot only
& Moving
& 0.960 & 0.701 & 0.964 & 0.995 & 0.833 \\
& & Avoidance
& 0.932 & 0.565 & 0.919 & 0.986 & 0.751 \\
\cdashline{1-8}
Go2-DrivoR
& Robot + Car
& Moving
& 0.947 & 0.662 & 0.949 & 0.995 & 0.805 \\
& & Avoidance
& 0.838 & 0.430 & 0.851 & 0.973 & 0.603 \\
\cdashline{1-8}
Proposed (Ray-embedded VGGT-$\Omega$)
& Robot only
& Moving
& 0.949 & \textbf{0.709} & 0.958 & 0.996 & 0.831 \\
& & Avoidance
& 0.851 & \textbf{0.588} & 0.838 & 0.986 & 0.681 \\
\cdashline{1-8}
\textbf{Proposed (Ray-embedded VGGT-$\Omega$)}
& \textbf{Robot + Car}
& Moving
& 0.964 & 0.703 & 0.973 & 0.999 & \textbf{0.840} \\
& & Avoidance
& \textbf{0.959} & 0.562 & \textbf{0.986} & \textbf{1.000} & \textbf{0.777} \\

\bottomrule
\end{tabular}
\end{table*}

Table~\ref{tab:openloop} presents open-loop navigation performance on JRDB, which is not used for training. The Moving split represents general robot motion, while the Avoidance split focuses on challenging pedestrian interactions. GT trajectories and Constant Velocity and Stop policies serve as oracle and non-learned references, respectively.

On the Moving split, Robot+Car joint training improved the Total score of the Ray-embedded VGGT-$\Omega$ planner from 0.831 to 0.840, whereas Go2-DrivoR degraded from 0.833 to 0.805. This contrast becomes more pronounced on the Avoidance split, where the proposed planner improved from 0.681 to 0.777, while Go2-DrivoR dropped from 0.751 to 0.603. Notably, the proposed planner achieved the highest NOC (0.959) and TTC (0.986) among learning-based planners, demonstrating improved collision avoidance despite a slight reduction in EP. These results suggest that camera geometry-conditioned representations facilitate positive cross-embodiment transfer.

Furthermore, the jointly trained proposed planner achieved the highest Total scores among all evaluated planners on both splits, outperforming DrivoR, CityWalker, and X-NavDP. Compared with CityWalker, the proposed planner achieved relative improvements of 4.2\% and 11.6\% on the Moving and Avoidance splits, respectively.

\subsection{Model Quantization}
\begin{table}[t]
    \centering
    \caption{Comparison of post-training quantization
    strategies for the VGGT-$\Omega$ backbone.
        }
    \label{tab:quantization}
    \setlength{\tabcolsep}{3pt}
    \renewcommand{\arraystretch}{1.15}
    \footnotesize
    \resizebox{\columnwidth}{!}{
    \begin{tabular}{lccccc}
        \toprule
        \raisebox{-1.2em}{Method} &
        \multicolumn{2}{c}{Precision} &
        \multicolumn{2}{c}{JRDB (PDMS) $\uparrow$} &
        Latency \\
        \cmidrule(lr){2-3}
        \cmidrule(lr){4-5}
        & Weight & Activation & Moving & Avoid. & FPS \\
        \midrule
        Original (PyTorch)
        & FP32 & BF16/FP32
        & 0.840 & 0.777 & 2.37 \\
        
        TensorRT baseline
        & BF16 & BF16
        & 0.839 & 0.777 & 4.81 \\
        \midrule
        
        Weight-only PTQ
        & INT8 & BF16
        & \textbf{0.840} & 0.779 & 4.85 \\
        
        Conventional PTQ (Max)
        & INT8 & INT8
        & 0.836 & 0.733 & \textbf{7.09} \\
        
        Conventional PTQ (Pct.)
        & INT8 & INT8
        & 0.836 & 0.745 & \textbf{7.09} \\
        \midrule
        
        Scene Token-aware PTQ (Max)
        & INT8/BF16$$
        & INT8/BF16$$
        & 0.836
        & \textbf{0.779}
        & 6.85 \\
        \bottomrule
    \end{tabular}
    }
\end{table}

To facilitate embedded deployment, we applied post-training quantization (PTQ) to the VGGT-$\Omega$ backbone in Nvidia Jetson AGX orin. Conventional INT8 quantization degrades avoidance performance due to activation outliers in the register tokens. To mitigate this issue, we employ token-aware PTQ, retaining special-token computations in BF16 while quantizing patch-token computations to INT8 within the DINO feature extractor. As shown in Table~\ref{tab:quantization}, our approach recovers avoidance performance with only 0.24 FPS of additional latency, achieving a $2.89\times$ backbone inference speedup on NVIDIA Jetson AGX Orin compared with the original PyTorch implementation.

\subsection{Closed-loop Navigation Evaluation}


\begin{table*}[!t]
\centering
\caption{Closed-loop navigation in unseen pedestrian-interaction scenarios (ReaDy-Go)}
\label{tab:closedloop}

\footnotesize
\setlength{\tabcolsep}{5pt}
\renewcommand{\arraystretch}{0.95}
\setlength{\aboverulesep}{0.2ex}
\setlength{\belowrulesep}{0.2ex}

\begin{tabular}{llcccccc}
\toprule
\textbf{Method} & \textbf{Training Data} &
\textbf{Success $\uparrow$} &
\multicolumn{3}{c}{\textbf{Collision $\downarrow$}} &
\textbf{Goal Prog. $\uparrow$} &
\textbf{Min. Clear. $\uparrow$} \\
\cmidrule(lr){4-6}
 & & & \textbf{All} & \textbf{Static} & \textbf{Ped.} & & \\
\midrule

\multicolumn{8}{l}{\textit{(A) Fisheye lens, square rig \;---\; TartanGround capture geometry}} \\
Go2-DrivoR               & Robot only            & 33.8 & 66.2 & 41.2 & 25.0 & 0.685 & 1.579 \\
               & Robot + Car & \textbf{66.2} & 33.8 & \textbf{1.2} & 32.5 & \textbf{0.780} & 1.148 \\
\cdashline{1-8}
Proposed (Ray-embedded VGGT-$\Omega$)    & Robot only            & 46.2 & 53.8 & 31.2 & 22.5 & 0.666 & 1.778 \\
 & Robot + Car & 65.0 & 35.0 & 3.8 & 31.2 & 0.777 & 1.199 \\
\midrule

\multicolumn{8}{l}{\textit{(B) Pinhole lens with SiT intrinsics, SiT rig with the rear camera at 180$^\circ$}} \\
Go2-DrivoR               & Robot only            & 40.0 & 60.0 & 27.5 & 32.5 & 0.729 & 1.141 \\
               & Robot + Car  & 50.0 & 50.0 & 18.8 & 31.2 & 0.742 & 1.193 \\
\cdashline{1-8}
Proposed (Ray-embedded VGGT-$\Omega$)    & Robot only            & 47.5 & 52.5 & 18.8 & 33.8 & 0.741 & 1.142 \\
 & Robot + Car & \textbf{57.5} & \textbf{42.5} & 18.8 & \textbf{23.8} & \textbf{0.768} & \textbf{1.245} \\

\bottomrule
\end{tabular}
\end{table*}

Table~\ref{tab:closedloop} summarizes closed-loop performance across 80 unseen pedestrian-interaction scenarios under fisheye and pinhole camera configurations. Robot+NAVSIM joint training improved success rates for both backbones under both configurations. In the fisheye setting, the improvement was primarily associated with reduced static collisions, although pedestrian collisions increased. Under the pinhole setting, the joint Ray-embedded VGGT-$\Omega$ model achieved a success rate of 57.5\% with the lowest pedestrian collision rate of 23.8\%.

The success rate of the co-trained Go2-DrivoR model decreased by 16.2 percentage points, from 66.2\% to 50.0\%, when the camera projection was changed. The decrease in the Ray-embedded VGGT-$\Omega$ model was smaller, at 7.5 percentage points. Considering that approximately 97\% of the pinhole images trained by the co-trained model were collected from the vehicle, these results demonstrate that camera-ray embedding mitigates the performance degradation that occurs when transferring representations learned from the vehicle's pinhole observations to the robot's different camera rig. Together with the open-loop results, the closed-loop evaluation shows more consistent navigation performance across heterogeneous camera configurations.

\subsection{Real-world Deployment Validation}

\begin{table}[t]
\centering
\caption{
Indoor Real-world pedestrian-avoidance performance of the proposed planner.
}
\label{tab:realworld}
\begin{tabular}{lccc}
\toprule
\textbf{Scenario} &
\textbf{Trials} &
\textbf{Success $\uparrow$} &
\textbf{Collision $\downarrow$} \\
\midrule

Static pedestrian
& 10 & 8/10 & 2/10 \\

Dynamic pedestrian
& 10 & 6/10 & 4/10 \\

\midrule
Overall
& 20 & 14/20 & 6/20 \\

\bottomrule
\end{tabular}
\vspace{-4mm}
\end{table}


\begin{figure*}[t]
    \centering
    \includegraphics[width=0.90\textwidth]{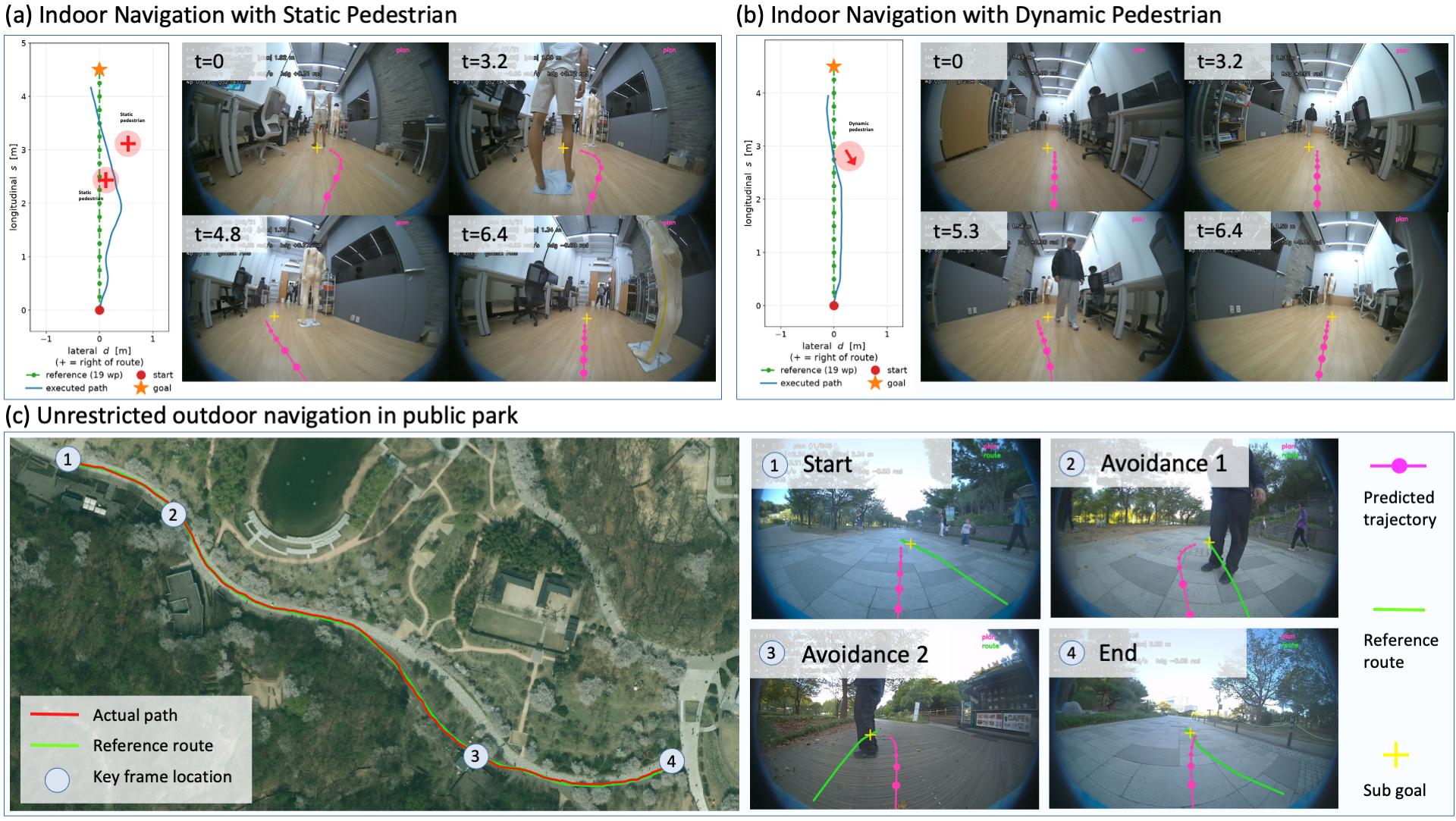}
    \vspace{-3mm}
    \caption{\textbf{Qualitative results of real-world indoor (upper) and outdoor (lower) pedestrian-avoidance navigation.}}
    \label{fig:indoor_result}
    \vspace{-3mm}
\end{figure*}

To verify the applicability of the proposed navigation planner in real-world environments, indoor pedestrian avoidance experiments and outdoor long-distance driving experiments were conducted.

For the indoor experiments, two scenarios involving static and dynamic pedestrians were designed, with ten trials performed for each condition. As shown in Table~\ref{tab:realworld}, the system achieved an 80\% success rate (8 out of 10 trials) in the static pedestrian condition and a 60 \% success rate (6 out of 10 trials) in the dynamic pedestrian condition. Across the total 20 trials, 14 successes and 6 collisions were observed, resulting in an overall success rate of 70\%. Fig.~\ref{fig:indoor_result}(a) and (b) illustrate representative indoor pedestrian avoidance results. In both static and dynamic pedestrian scenarios, the robot adjusted its trajectory through closed-loop replanning to avoid pedestrians before returning to the reference path and proceeding toward the target.


Additionally, long-distance driving experiments were also conducted in an outdoor environment. As shown in Fig.~\ref{fig:indoor_result}-(c), the robot traveled from the starting point to the target point along a predefined reference route. In sections where pedestrians were present, the planner generated a trajectory deviating from the reference route to bypass them, subsequently returning to the reference route after clearing the obstacles. Notably, it was observed that the robot maintained the overall navigation route while generating local trajectories based on real-time camera observations throughout the continuous long-distance drive. These results qualitatively demonstrate that the proposed method is applicable not only to obstacle avoidance in confined indoor settings but also to long-range navigation in real-world outdoor environments.
\section{CONCLUSIONS}

In this paper, we proposed a camera-agnostic robot navigation framework that leverages cross-embodiment transfer from vehicle navigation data. Ray-VGGT-$\Omega$ incorporates camera-ray information into a geometry-pretrained backbone to handle heterogeneous camera configurations, while Cross-Embodiment Joint Training enables vehicle and robot navigation data to be jointly utilized within a shared propose-and-score planner. Incorporating vehicle navigation data improves target-robot performance on held-out open-loop evaluations, with larger gains in pedestrian-avoidance scenarios. The improvements are also reflected in closed-loop navigation through increased success rates and reduced collision failures. These results demonstrate the potential of vehicle navigation data as transferable experience for robot navigation across heterogeneous camera and embodiment settings.

\addtolength{\textheight}{-12cm}   







\bibliographystyle{IEEEtran}
\bibliography{references}

\end{document}